\documentclass[11pt,a4paper]{article}
\usepackage[margin=25mm]{geometry}
\usepackage{amsmath,amssymb,amsthm,mathtools,graphicx,booktabs,hyperref,microtype}
\hypersetup{colorlinks=true,linkcolor=black,citecolor=blue,urlcolor=blue}
\newtheorem{theorem}{Theorem}

\newcommand{\R}{\mathbb R}
\newcommand{\E}{\mathbb E}
\newcommand{\tr}{\operatorname{Tr}}

\title{Contextual Probability from Semantic Minimality: Exact Information Costs in Decision Making}
\author{Song-Ju Kim\\SOBIN Institute LLC, Kawanishi, Hyogo, Japan\\\texttt{kim@sobin.org}}
\date{}
\begin{document}
\maketitle
\begin{abstract}
How does the requirement of semantic minimality constrain the probabilistic representation of decision systems? We investigate this question using a shared-resource decision model in which different preparation procedures can have identical operational meaning. By combining the relative-score structure of the tug-of-war (TOW) principle for efficient decision-making with generalized noncontextuality and information theory, we derive two exact information-cost functions that quantify how much preparation information a classical representation must retain to reproduce the decision statistics. We show that preserving operational equivalences can force a classical representation to retain information about a preparation axis that is invisible to every permitted readout after sign randomization, and determine exactly how relaxing a measurement equivalence reduces that cost. A reward-driven learning protocol demonstrates how this representational obstruction emerges through adaptation, while a physical realization illustrates the removal of redundant distinctions without altering decision statistics. These findings establish semantic minimality as a quantitative principle for understanding contextual probability and provide a theoretical basis for designing information-efficient systems that integrate multiple contexts within a shared representation.
\end{abstract}

\section{Introduction}
A probability representation should retain the distinctions needed to predict a system's behavior. If two preparation procedures give identical predictions for every allowed measurement, treating them as the same state is a natural form of representational economy. We call this requirement \emph{semantic minimality}: eliminate distinctions irrelevant to the declared operational task while preserving its predictive content. The task and the allowed operations determine which distinctions are redundant. Generalized noncontextuality formalizes a closely related principle by requiring operationally equivalent preparations or effects to have identical ontological representations \cite{spekkens}. For finite prepare--measure experiments, systematic polytope methods characterize the resulting constraints \cite{schmidineq}.

The quantitative question is what happens when such identifications cannot be preserved by a common classical representation of the data. Relative-entropy measures and resource theories characterize contextual correlations and their transformations \cite{grudka,amaral,duarte}. Oblivious communication tasks relate operational equivalence to restrictions on accessible information \cite{parity}, and the information cost of simulating preparation contextuality has been studied using optimal guessing probabilities \cite{tavakoli}. These approaches motivate an exact Shannon-information question: how much information about an operationally redundant preparation choice must a classical hidden state retain, and how does that minimum depend on which measurement identities are enforced? The question is relevant to shared representations in decision systems and to quantum-like probability models of cognition \cite{busemeyer}.

We construct a concrete experiment from the tug-of-war (TOW) principle for efficient decision-making, in which a shared resource couples relative scores \cite{tow}. Physical constraints on reward-driven updates can influence search performance \cite{corr}; here the relative-score geometry determines three comparison directions, forming the trine scenario with a known noncontextual ceiling $5/6$ \cite{mazurek} and an additional signed-mixture equivalence \cite{pan}. Once the sign of a preparation is randomized, its axis is invisible to every allowed readout. Nevertheless, a common classical hidden state may have to retain that axis to reproduce the full signed-preparation table. Our earlier quantum TOW study concerned shared-event repair and learning in a five-event exclusivity scenario, using the Klyachko--Can--Binicio\u{g}lu--Shumovsky (KCBS) inequality \cite{qtow1,kcbs}. Here we instead quantify preparation-axis information in a trine experiment, in the spirit of requirement-first realization \cite{spacetime}.

The central contribution is the exact minimum Shannon mutual information between the preparation axis and the hidden state, across the entire visibility range and for two response classes. Unlike a distance from the observed statistics to a noncontextual set, the cost is evaluated over hidden-state encoders that reproduce the same statistics exactly. Unlike guessing-probability costs, it measures the average Shannon information retained by those encoders. One response class preserves the fair-coin measurement equivalence; the other relaxes it. Both optima admit explicit attaining encoders. We connect these results to reward-driven preparation and to an operational reduction that removes redundant distinctions while preserving the comparison statistics. Simplex embeddability and operational shadows \cite{schmid,shadow} provide the geometric setting for the latter construction. The two information theorems use classical probability alone; the learning protocol and physical realization give complementary interpretations of the same operational obstruction.

\section{Relative-score semantics and the finite experiment}
Consider three exchangeable scores $X=(X_A,X_B,X_C)$, where $X_A$, $X_B$ and $X_C$ encode the relative preferences for alternatives A, B and C. When only differences matter, $X\sim X+c(1,1,1)$ for any real $c$, giving the canonical representative $x=X-\overline X(1,1,1)$, where $\overline X=(X_A+X_B+X_C)/3$ and $\sum_i x_i=0$. This is a semantic gauge rather than a physical conservation law. The zero-sum subspace is invariant under pairwise TOW-like transfers, making it a natural shared-resource carrier. Let the oriented axes of AB, BC, CA be
\begin{equation}
 n_1=\frac{(1,-1,0)}{\sqrt2},\quad n_2=\frac{(0,1,-1)}{\sqrt2},\quad n_3=\frac{(-1,0,1)}{\sqrt2}.
\end{equation}
The index $i=1,2,3$ labels the comparisons AB, BC and CA, respectively; the orientation is from the second alternative to the first. Direct addition gives $\sum_i n_i=0$. Their Gram matrix $G$ records the pairwise overlaps:
\begin{equation}
 G_{ij}=n_i\cdot n_j=\frac{3\delta_{ij}-1}{2},\qquad
 G=\begin{pmatrix}1&-1/2&-1/2\\-1/2&1&-1/2\\-1/2&-1/2&1\end{pmatrix},
\end{equation}
where $\delta_{ij}=1$ for $i=j$ and zero otherwise. Thus distinct axes subtend $120^\circ$; this symmetric three-axis geometry is called a trine. Identify their plane with $\R^2$. The scalar comparisons are invariant under common offsets. We represent the normalized relative scores by a dimensionless vector $r$ in the unit disk of this plane, so $\|r\|\leq1$. Its projection $n_j\cdot r$ represents the signed strength of preference in comparison $j$. Let $p(+|j,r)$ be the probability of choosing the first alternative of comparison $j$. For an affine function, exchange of the two alternatives sends $n_j\cdot r$ to its negative and leaves the orthogonal coordinate unchanged. Requiring the probability to become its complement fixes the constant to $1/2$ and removes the orthogonal coefficient. Calibration at $r=n_j$ to probability one fixes the remaining coefficient to $1/2$. Thus
\begin{equation}\label{eq:readout}
 p(+|j,r)=\frac{1+n_j\cdot r}{2}.
\end{equation} Equation~\eqref{eq:readout} is selected by affine mixing, exchange symmetry and sharp calibration.

The operational experiment has six preparations $P_{i,s}$ ($s=\pm1$), associated with $r=s v n_i$, $0\leq v\leq1$, and three measurements $M_j$. The preparation sign $s$ specifies which alternative of comparison $i$ is favored: $+1$ favors the first and $-1$ the second. The visibility $v$ is the magnitude of the prepared preference; $v=0$ is neutral and $v=1$ gives a certain outcome in the trained comparison. Its entire probability table and matched-sign recall are
\begin{equation}\label{eq:table}
 T_{i,s;j}:=p(+|j,P_{i,s})=\frac{1+s v G_{ij}}{2},\qquad
 F=\frac16\sum_{i,s}p(s|i,P_{i,s})=\frac{1+v}{2}.
\end{equation}
Table~\ref{tab:probabilities} lists all 18 probabilities of the positive outcome; the negative-outcome probabilities are their complements. For example, $P_{1,+}$ favors A over B, so the AB readout returns A with probability $(1+v)/2$. The same preparation reduces the positive-outcome probabilities of BC and CA to $(1-v/2)/2$. The matched-sign recall $F$ is the probability of recovering the trained sign when the measurement matches the preparation axis, averaged uniformly over the six preparations.
\begin{table}[htbp]
\centering
\caption{Complete positive-outcome probability table of the three-comparison experiment. Each row is a separate preparation; columns denote independently selected comparison measurements.}\label{tab:probabilities}
\begin{equation*}
\begin{array}{c|ccc}
 & M_1(+) & M_2(+) & M_3(+)\\\hline
 P_{1,+}&(1+v)/2&(1-v/2)/2&(1-v/2)/2\\
 P_{1,-}&(1-v)/2&(1+v/2)/2&(1+v/2)/2\\
 P_{2,+}&(1-v/2)/2&(1+v)/2&(1-v/2)/2\\
 P_{2,-}&(1+v/2)/2&(1-v)/2&(1+v/2)/2\\
 P_{3,+}&(1-v/2)/2&(1-v/2)/2&(1+v)/2\\
 P_{3,-}&(1+v/2)/2&(1+v/2)/2&(1-v)/2
\end{array}
\end{equation*}
\end{table}
In Table~\ref{tab:probabilities} the first index labels the trained comparison and the second its sign; the measurement choice $j$ is an independent input and is not the preparation axis. All statistics are unconditional on learning success. The same terminal table can be realized by other allocations of preparation and readout attenuation. For $v>0$, the three comparison directions span the plane, so the complete set of affine preparation identities follows from the following three independent relations:
\begin{align}
 \bar P_1=\bar P_2=\bar P_3,\qquad &\bar P_i=(P_{i,+}+P_{i,-})/2,\label{eq:pair}\\
 \frac13\sum_i P_{i,+}&=\frac13\sum_i P_{i,-}.\label{eq:sign}
\end{align}
These are equalities of operational preparations: all their allowed measurement probabilities agree. Both sides of each identity represent the zero vector. The measurement identity is
\begin{equation}\label{eq:coin}
 \frac13\sum_j M_j(+)\ \simeq\ \frac13\sum_j M_j(-)\ \simeq\ \tfrac12\,\mathbf{1},
\end{equation}
where $\simeq$ denotes equality of effects (probability functions) and $\mathbf{1}$ is the certain effect. Indeed, averaging Eq.~\eqref{eq:readout} over $j$ gives $1/2+(\sum_j n_j)\cdot r/6=1/2$ for every $r$. Thus a uniformly chosen comparison, with its identity discarded, has the same binary statistics as a fair coin. The finite operational fragment includes classical mixtures of preparations, mixtures of measurements and classical postprocessings of their outcomes. Equivalence is defined relative to this fragment; additional readouts may distinguish the same procedures. For $v>0$, the six preparations have a two-dimensional affine hull, so the three independent relations in Eqs.~\eqref{eq:pair} and \eqref{eq:sign} generate all their affine dependencies. At $v=0$ all six are operationally identical.

\section{Exact noncontextual boundary}\label{sec:boundary}
A classical simulator consists of preparation distributions $\mu_{i,s}$ on an arbitrary common hidden space and normalized response probabilities $\xi(o|j,\lambda)$, $o=\pm1$, satisfying
\begin{equation}\label{eq:ontic}
 p(o|i,s,j)=\int \mu_{i,s}(\mathrm d\lambda)\,\xi(o|j,\lambda).
\end{equation}
The later measurement choice is independent of the preparation and hidden state; the decoder cannot access $(i,s)$ except through $\lambda$. Any preparation-dependent side record available to it is part of $\lambda$. Let $\Lambda$ denote the random hidden state and $\lambda$ a particular value. We allow arbitrary hidden spaces and stochastic responses. Write preparation densities relative to their common dominating measure $\omega$, the average of the six preparations, and define
\begin{align}
 \mu_i(\lambda)&=\frac{\mu_{i,+}(\lambda)+\mu_{i,-}(\lambda)}{2},\\
 a_i(\lambda)&=\frac{\mu_{i,+}(\lambda)-\mu_{i,-}(\lambda)}{2\mu_i(\lambda)},\\
 b_j(\lambda)&=2\xi(+|j,\lambda)-1.
\end{align}
The value of $a_i$ on zero-density sets is immaterial. The density $\mu_i$ describes the preparation after its sign has been forgotten. The signed bias $a_i$ describes how strongly a hidden state distinguishes the two signs: $a_i=0$ means that they are equally likely given the axis and hidden state, and $a_i=\pm1$ identifies one sign with certainty. The measurement bias $b_j$ describes the preference of the classical decoder for the positive outcome of measurement $j$. Both biases lie in $[-1,1]$. Inverting the definitions gives $\mu_{i,s}=\mu_i(1+s a_i)$ and $\xi(o|j,\lambda)=(1+o b_j)/2$. Throughout, an expectation with subscript $\mu_i$ is taken with respect to that preparation distribution. Substituting these identities into Eq.~\eqref{eq:ontic}, the full signed table requires
\begin{align}
 \E_{\mu_i}a_i&=0,\qquad \E_{\mu_i}b_j=0,\\
 \E_{\mu_i}(a_i b_j)&=vG_{ij}.\label{eq:moments}
\end{align}
The first equality follows from normalization of both signed preparations; the other two follow by adding and subtracting their measured biases. In particular, the diagonal moments $\E_{\mu_i}(a_i b_i)=v$ quantify matched-sign recall, whereas the off-diagonal moments enforce the cross-comparison statistics.

Preparation noncontextuality represents operationally equivalent preparations by the same hidden-state distribution. Applied to Eq.~\eqref{eq:pair}, it requires $\mu_1=\mu_2=\mu_3=\mu$. Measurement noncontextuality represents equivalent effects by the same response function. Classical randomization is represented by the corresponding convex combination of response functions: a uniform choice of measurement with the choice discarded has response $\tfrac13\sum_j\xi(+|j,\lambda)$. The certain effect has response one, so an independent fair coin has response $1/2$. Consequently Eq.~\eqref{eq:coin} requires
\[
 \frac13\sum_j\xi(+|j,\lambda)=\frac12\quad\Longleftrightarrow\quad \sum_j b_j(\lambda)=0
\]
almost surely with respect to the dominating measure. Conversely, for $v>0$, this constraint together with normalization and affine representation of classical mixtures and postprocessings preserves every effect equivalence in the declared fragment: the centered comparison effects span a plane and their sole independent linear relation is the zero sum. The admissible bias vectors therefore form the hexagon $\mathcal B=[-1,1]^3\cap\{\sum_j b_j=0\}$, whose six vertices $B$ are the permutations of $(1,-1,0)$. At these vertices $\sum_i|b_i|=2$, and convexity extends this bound throughout the hexagon. The matched-sign recall therefore satisfies \cite{mazurek}
\begin{align}
 F&=\frac12+\frac16\E_\mu\sum_i a_i b_i\\
 &\leq\frac12+\frac16\E_\mu\sum_i|b_i|\leq\frac56.
\end{align}
Full preparation noncontextuality preserves Eq.~\eqref{eq:sign} as well. Substitution of $\mu_{i,\pm}=\mu(1\pm a_i)$ gives $\mu\sum_i a_i=0$, so $\sum_i a_i=0$ almost surely under $\mu$. This places $a$ in the same hexagon and yields $\sum_i|a_i|\leq2$. The same recall ceiling follows even when $b$ is unrestricted, by $\sum_i a_i b_i\leq\sum_i|a_i|$. For the stated fragment the bound is tight: for $v\leq2/3$, define $\mu_{i,s}(b)=(1+\tfrac32 v s b_i)/6$ on $B$. Under the uniform distribution on $B$, each component is nonzero at four of the six vertices, giving $\E b_i^2=2/3$. Symmetry and $\sum_j b_j=0$ give $\E b_i b_j=-1/3$ for $i\ne j$. Thus $\E b_i b_j=(2/3)G_{ij}$, and the proposed densities produce $\E_{\mu_{i,s}} b_j=svG_{ij}$ as required. The pair mixtures are uniform on $B$ and the signed triple mixtures agree because $\sum_i b_i=0$. Every mixture of effects is represented affinely: the identity effect is fixed, each binary complement is preserved, and the sole linear dependence of the three centered comparison effects is their zero sum. These facts preserve all affine preparation and effect relations in the stated fragment. Thus full noncontextual embeddability holds exactly for $0<v\leq2/3$. At $v=0$ a fair-coin model suffices. This statement does not extend automatically to additional measurements or transformations.

\section{Two exact Shannon information frontiers}\label{sec:frontier}
Choose the random preparation axis $J\in\{1,2,3\}$ uniformly and choose the preparation sign $s=+1$ or $-1$ independently with probability $1/2$. In the operational experiment all three resulting preparations are identical. In a classical simulation we measure the retained axis information by $\mathcal C=I(J;\Lambda)$, with $p(\lambda|J=i)=\mu_i(\lambda)$. Equivalently, writing $\bar\mu=(\mu_1+\mu_2+\mu_3)/3$, the cost is $\mathcal C=\tfrac13\sum_i D_{\mathrm{KL}}(\mu_i\Vert\bar\mu)$, with base-two logarithms. Here $D_{\mathrm{KL}}$ denotes Kullback--Leibler divergence, $\int p\log_2(p/q)$ for distributions with densities $p,q$. Let $h_2(q)=-q\log_2 q-(1-q)\log_2(1-q)$ with $0\log_2 0=0$ be binary Shannon entropy in bits, and define
\begin{equation}
 d(q)=\log_2 3-h_2(q)-1+q
 =D_{\mathrm{KL}}(\operatorname{Bern}(q)\Vert\operatorname{Bern}(1/3)).
\end{equation}
Here $\operatorname{Bern}(q)$ denotes the Bernoulli distribution with success probability $q$. The function $d(q)$ measures the information deficit relative to a uniform three-axis posterior when one axis has probability $q$ and the remaining two share probability $1-q$ equally. It is nonnegative, convex, and zero at $q=1/3$. We call $\mathcal C$ the \emph{axis leakage}: the information about the preparation axis carried by the hidden state after the sign is averaged out. We minimize it over classical simulations of the full table (\ref{eq:table}), with the measurement choice independently selected and no preparation label available at readout except through $\Lambda$. In both optimizations the six preparation measures are arbitrary; in particular, preparation noncontextuality is not imposed as an additional constraint. The cost tests how closely its axis-mixture requirement can be met while reproducing the full table. For each $i,j$, $p(+|j,\bar P_i)=1/2$, so the mutual information between $J$ and the outcome of any independently selected terminal measurement is zero. Nevertheless a classical hidden state may retain axis information. The label $J$ records only the preparation axis, not the sign or the complete learning history. The cost is an information quantity in bits, rather than a count of physical storage cells or a communication rate. Zero leakage is equivalent to Eq.~\eqref{eq:pair} at the hidden-state level; for $v>0$, full preparation noncontextuality additionally requires Eq.~\eqref{eq:sign}. At $v=0$ all preparations are equivalent and a common fair-coin encoder realizes zero cost.

We consider two nested classes of simulations of Eq.~\eqref{eq:ontic}: (i) arbitrary stochastic hidden-state encoders with $b(\lambda)\in\mathcal B$ almost surely, and (ii) arbitrary stochastic encoders with $b(\lambda)\in[-1,1]^3$. Classical mixtures and postprocessings retain their probabilistic meaning in both classes; only in class (i) must the fair-coin identity be preserved at the hidden-state level. Thus the results concern all hidden spaces and all stochastic responses in these classes, not a prescribed finite alphabet, a symmetric encoder, or a deterministic response model. Appendix~\ref{app:lp} proves that a finite vertex representation suffices for the optimal value and verifies the optima independently.

\begin{theorem}[Measurement-noncontextual simulation cost]
Over all simulations of the full table~\eqref{eq:table} in class (i), preserving the fair-coin measurement equivalence almost surely, the minimum Shannon axis leakage $C_{\mathrm{MNC}}$ (MNC: measurement noncontextuality) is
\begin{equation}\label{eq:mnc}
 C_{\mathrm{MNC}}(v)=\begin{cases}0,&0\leq v\leq2/3,\\d(1-v),&2/3<v\leq1.\end{cases}
\end{equation}
\end{theorem}
\begin{proof}
Let $q_i(\lambda)=\mu_i(\lambda)/(3\bar\mu(\lambda))$ be the posterior probability $\Pr(J=i|\Lambda=\lambda)$ obtained by Bayes' rule. Set $q_{\min}=\min_i q_i$. The function $\sum_i q_i|b_i|$ is convex in $b$, so its maximum on the response hexagon occurs at a vertex. There, one component vanishes and the other two have unit magnitude; choosing the zero at a minimum-posterior index gives $1-q_{\min}$. Averaging the three matched moments in Eq.~\eqref{eq:moments}, we obtain
\begin{align}
 v&=\frac13\sum_i\E_{\mu_i}(a_i b_i)
 =\E_{\bar\mu}\sum_i q_i a_i b_i\\
 &\leq\E_{\bar\mu}\sum_i q_i|b_i|\leq1-\E_{\bar\mu}q_{\min}.
\end{align}
Intuitively, a hidden response can be fully biased toward at most two of the three axes. To reproduce a large matched moment, the posterior must therefore assign relatively little weight to the third axis.

For fixed $q_{\min}$, the entropy of the posterior is maximized when the other two probabilities are equal. Define $f(q)=h_2(q)+1-q$, the entropy of $(q,(1-q)/2,(1-q)/2)$. It is concave, and $f'(q)=\log_2[(1-q)/(2q)]\geq0$ for $0<q\leq1/3$. Since $q_{\min}\leq1/3$ and $\E q_{\min}\leq1-v$, for $v>2/3$ Jensen's inequality gives
\begin{align}
 H(J|\Lambda)&\leq\E_{\bar\mu}f(q_{\min})\\
 &\leq f(\E_{\bar\mu}q_{\min})\leq f(1-v)=h_2(1-v)+v.
\end{align}
Subtracting from $H(J)=\log_2 3$ gives $\mathcal C\geq d(1-v)$, the first claimed lower bound. For $v\leq2/3$, nonnegativity supplies the lower bound zero.

\emph{Attainment.} For $2/3<v\leq1$, take $\mu_i(b)=(1-v)/2$ if $b_i=0$, and $v/4$ otherwise, with $\mu_{i,s}(b)=\mu_i(b)(1+s b_i)$. For a given axis there are two vertices with $b_i=0$ and four with $|b_i|=1$, so $2(1-v)/2+4v/4=1$. Global sign reversal cancels $\E_{\mu_i}b_i$, ensuring normalization of the signed distributions. Moreover, $\E_{\mu_i}b_i^2=v$ and $\E_{\mu_i}b_i b_j=-v/2$ for $j\ne i$, by permutation symmetry and the zero-sum identity. Thus all of Eq.~\eqref{eq:moments} holds with $a_i=b_i$. The posterior over $J$ is a permutation of $(1-v,v/2,v/2)$ at each vertex; the entropy bound is attained. Below the threshold the preceding noncontextual encoder gives zero cost.
\end{proof}

\begin{theorem}[Unrestricted measurement simulation cost]\label{thm:free}
Over all simulations of the full table~\eqref{eq:table} in class (ii), with unrestricted measurement biases, the minimum axis leakage $C_{\mathrm{free}}$ is
\begin{equation}\label{eq:free}
 C_{\mathrm{free}}(v)=\begin{cases}0,&0\leq v\leq4/5,\\
 \dfrac{1+v}{2}\,d\!\left(\dfrac{2v-1}{1+v}\right),&4/5<v\leq1.
 \end{cases}
\end{equation}
The same preparation--measurement statistics and independent measurement choice are required in both theorems.
\end{theorem}
\begin{proof}
Conditionally on $\lambda$, sample a binary response vector by drawing each of its components from the corresponding response distribution, independently of the preparation. Append the vector to the hidden state. This makes all three measurement responses deterministic while preserving the joint preparation--response statistics. In particular, for the sampled vector $B_{\rm rnd}$, $I(J;\Lambda,B_{\rm rnd})=I(J;\Lambda)+I(J;B_{\rm rnd}|\Lambda)=I(J;\Lambda)$ because the sampling depends only on the original hidden state. This refinement preserves the observed table; it is available when the fair-coin identity is not imposed pointwise. The enlarged hidden state can be taken to carry a response vector $b\in\{\pm1\}^3$. For a hidden state with all three responses equal, define the class $U$; otherwise there is a unique minority index. Let $p_U=\Pr(U)$ be the total probability of a unanimous response vector and $p_V=\Pr(\neg U, J\text{ is minority})$ the joint probability of a nonunanimous response and a preparation axis at its minority index. The joint law is that of the uniform axis $J$ and the enlarged hidden state. The subscripts denote the three response events defined below. For instance, for $b=(1,-1,1)$, index 2 is the minority index. Set $c=a_J b_J\in[-1,1]$, the signed matched response at the selected axis. Write $V$ for the event that the response is nonunanimous and $J$ is its minority index, and $W$ for the remaining event. The three contributions to the mean matched response are
\[
 m_U=\E[c\,\mathbf1_U],\qquad m_V=\E[c\,\mathbf1_V],\qquad m_W=\E[c\,\mathbf1_W],
\]
where $\mathbf1_E$ is the indicator of event $E$. Their probability masses are $p_U,p_V,1-p_U-p_V$, respectively. These are unnormalized expectations, so each absolute value is bounded by the mass of its class. The observed matched and off-diagonal moments imply
\begin{equation}
 v=m_U+m_V+m_W,\qquad 0=3m_U-m_V+m_W,
\end{equation}
The first relation follows from $\E c=v$. For the second, the full probability table gives
\[
 \E[a_J\textstyle\sum_j b_j]=\frac{v}{3}\sum_{i,j}G_{ij}=0.
\]
Since $b_J^2=1$, its integrand is $c\,b_J\sum_j b_j$. The factor multiplying $c$ is $3$ on $U$, $-1$ on $V$ and $+1$ on $W$. This gives the second relation and explains why off-axis statistics constrain the minimum information cost. Solving the two linear equations gives $m_V=v/2+m_U$ and $m_W=v/2-2m_U$. The mass bounds give $m_U\geq-p_U$, $m_V\leq p_V$ and $m_V+m_W=v-m_U\leq1-p_U$, the last implying $m_U\geq v-1+p_U$. Substitution in $p_V\geq v/2+m_U$ gives
\begin{equation}\label{eq:qbound}
 m_U\geq\max(-p_U,v-1+p_U),\quad
 p_V\geq v/2+\max(-p_U,v-1+p_U).
\end{equation}

\emph{Information bound.} On $U$ the entropy of $J$ is at most $\log_2 3$. For a hidden state outside $U$, let $q$ be the posterior probability that $J$ equals its minority index. The other two axes have posterior probabilities $(1-q)w$ and $(1-q)(1-w)$ for some $w\in[0,1]$ (arbitrary when $q=1$). The entropy chain rule gives
\[
 H(J|\Lambda=\lambda)=h_2(q)+(1-q)h_2(w)\leq h_2(q)+1-q.
\]
Thus no symmetry of the posterior is assumed for the lower bound. The information deficit is exactly $d(q)+(1-q)[1-h_2(w)]$, and is minimized when the other two axes share their total probability equally. The conditional mean of $q$ outside $U$ is $p_V/(1-p_U)$. Using the convexity of $d$,
\begin{equation}
 I(J;\Lambda)\geq (1-p_U)\E[d(q)|\neg U]
 \geq(1-p_U)d\left(\frac{p_V}{1-p_U}\right).
\end{equation}
For $v>4/5$, $p_U=1$ is infeasible: the two moment equations would imply $v=0$. Dividing Eq.~\eqref{eq:qbound} by $1-p_U$ gives
\begin{equation}
 \frac{p_V}{1-p_U}\geq q_0(p_U)=\begin{cases}
 \dfrac{v/2-p_U}{1-p_U}, & p_U\leq p_{U,*} ,\\[2mm]
 \dfrac{3v/2-1+p_U}{1-p_U},& p_U\geq p_{U,*} ,
 \end{cases}\qquad p_{U,*}=\frac{1-v}{2}.
\end{equation}
The two branches meet where $-p_U=v-1+p_U$. The first ratio decreases with $p_U$, and the second increases, giving the minimum
\[
 q_*=q_0(p_{U,*})=\frac{2v-1}{1+v}>\frac13.
\]
The derivative $d'(q)=\log_2[2q/(1-q)]$ is positive on this interval. Hence $I(J;\Lambda)\geq L(p_U)$, where $L(p_U)=(1-p_U)d(q_0(p_U))$. It remains to minimize $L$, rather than just $q_0$: increasing $p_U$ also decreases the fraction of nonunanimous responses. Differentiating on each branch, with $q=q_0(p_U)$, gives
\begin{align}
 (1-p_U)q_0'(p_U)&=\begin{cases}q-1,&p_U<p_{U,*},\\1+q,&p_U>p_{U,*},\end{cases}\\
 L'(p_U)&=\begin{cases}-d(q)+(q-1)d'(q),&p_U<p_{U,*},\\-d(q)+(1+q)d'(q),&p_U>p_{U,*} .\end{cases}
\end{align}
The first derivative is nonpositive because $d(q)\geq0$ and $q\leq1$. Convexity, together with $d(1/3)=0$, yields $d(q)\leq(q-1/3)d'(q)$, so the second derivative is nonnegative. These signs hold on the feasible parts of the branches, where $q_0(p_U)\leq1$, with endpoint values taken by continuity. The minimum occurs at $p_U=p_{U,*}$, giving
\[
 I(J;\Lambda)\geq (1-p_{U,*})d(q_*)
 =\frac{1+v}{2}d\left(\frac{2v-1}{1+v}\right).
\]
For $v\leq4/5$ the lower bound zero follows from nonnegativity.

\emph{Attainment.} For $4/5\leq v\leq1$, use the eight deterministic vertices. Assign $\mu_i(b)=p_{U,*}/2$ on each of the two all-equal vertices, $(1-p_{U,*})q_*/2$ on each of the two vertices where $i$ is minority, and $(1-p_{U,*})(1-q_*)/4$ on each of the four remaining vertices, with $q_*=(2v-1)/(1+v)$. The sum of the eight vertex weights is
\[
 p_{U,*}+(1-p_{U,*})q_*+(1-p_{U,*})(1-q_*)=1.
\]
Set $a_i=-b_i$ on all-equal vertices, $a_i=b_i$ otherwise, and $\mu_{i,s}=\mu_i(1+s a_i)$. This choice saturates the mass bounds in the lower-bound argument: at $p_U=p_{U,*}$, $m_U=-p_U$, $m_V=p_V$ and $m_W=1-p_U-p_V$. Since $c=a_Jb_J$, these three equalities are attained by $c=-1$ on $U$ and $c=+1$ on its complement. The sign is therefore encoded oppositely to the matched response on unanimous vertices and consistently with it elsewhere. Thus the unanimous mass sacrifices some matched recall but permits the three comparison moments to satisfy their zero-sum relation. The matched bias is $1-2p_{U,*}=v$. The sum of the three signed measurement moments in a fixed preparation row is $-3p_{U,*}+(1-p_{U,*})(1-2q_*)=0$, so permutation symmetry forces both off-diagonal moments to be $-v/2$. Global sign symmetry enforces normalization and zero unsigned biases. The two unanimous vertices have a uniform axis posterior. At each nonunanimous vertex, the posterior gives its minority index probability $q_*$ and the other two indices probability $(1-q_*)/2$ each. The corresponding entropy deficits are zero and $d(q_*)$, respectively. Their probability-weighted mean is $(1-p_{U,*})d(q_*)$, which attains the lower bound. At $v=4/5$ one has $p_{U,*}=1/10$ and $q_*=1/3$, hence zero axis leakage. However, the positive and negative triple mixtures $\nu_\pm=\tfrac13\sum_i\mu_{i,\pm}$ differ: their total variation distance is $\tfrac13\mathbb E_\mu|\sum_i a_i|=\tfrac13[3(1/10)+1(9/10)]=2/5$. This quantifies the remaining signed-mixture distinction despite the exact removal of axis leakage. For smaller $v$, scale $a_i$ by $5v/4$ at this endpoint, retaining zero axis leakage and all table entries.
\end{proof}

\begin{figure}[htbp]
 \centering\includegraphics[width=.79\linewidth]{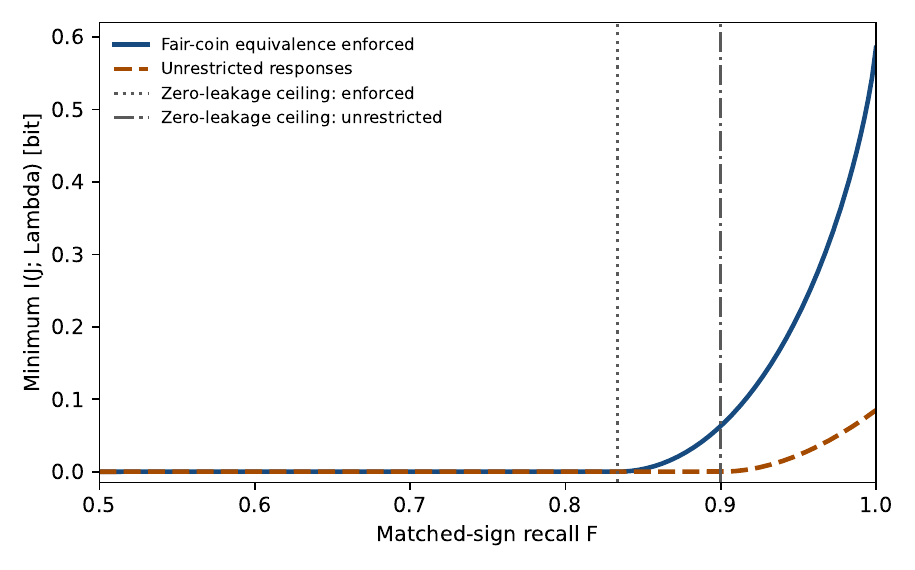}
 \caption{Exact minimum axis leakage for the trine table. Solid blue: fair-coin equivalence enforced; dashed orange: unrestricted responses. The dotted and dash-dotted vertical lines mark the respective zero-leakage ceilings. The two lines quantify the information saved by relaxing the fair-coin identity.}
 \label{fig:frontiers}
\end{figure}

Figure~\ref{fig:frontiers} compares the two frontiers for exactly the same probability table. In particular, relaxing Eq.~\eqref{eq:coin} allows zero axis leakage up to $F=9/10$, compared with $5/6$ when it is enforced. As Table~\ref{tab:costs} shows, this relaxation reduces the required information throughout the high-recall regime. At perfect recall the difference is exactly $1/2$ bit. The separation between the two curves isolates the information cost of enforcing the measurement identity while maintaining the same task statistics.
\begin{table}[htbp]
\centering
\caption{Exact minimum axis leakage (bits) for representative matched-sign recall values, calculated from Eqs.~\eqref{eq:mnc} and \eqref{eq:free}. Values are rounded to six decimal places.}\label{tab:costs}
\begin{tabular}{ccc}\toprule
Recall $F$ & Fair-coin identity enforced & Unrestricted responses\\\midrule
$5/6$ & 0 & 0\\
$0.90$ & 0.063034 & 0\\
$0.95$ & 0.215967 & 0.022871\\
$0.975$ & 0.348566 & 0.049504\\
$1$ & 0.584963 & 0.084963\\\bottomrule
\end{tabular}
\end{table}

\paragraph{Numerical checks.} Explicit encoders were tested at 203 visibility values. The maximum absolute probability/normalization/information discrepancy was $3.89\times10^{-16}$. Full-table supporting-plane bounds and independent convex minimization, without encoder symmetry imposed, confirm the analytical values (Appendix~\ref{app:lp}). Exact rational arithmetic further verifies both attaining encoders and their posterior types at 105 rational visibilities, including both thresholds and the endpoints.

\paragraph{Relation to shared-state information costs.} The external-label model of Ref.~\cite{qtow2} factors a single channel as $C\to M\to Y$. Its unrestricted information optimum is $I(C;Y)$: data processing gives the lower bound and $M=Y$ attains it. The conditional information-allocation framework \cite{qtow2e} instead specifies a shared state $S$ and bounds the information in a mediator through $I(C;O\mid S)\leq I(C;M\mid S)$. Here there are several independently selected measurements and six signed preparations. After averaging the sign, the information about $J$ in the outcome of every individual measurement vanishes. The positive information costs arise because a \emph{common} hidden representation must reproduce all signed-preparation statistics; the fair-coin constraint restricts its responses further.

\paragraph{Relation to Bell-type correlation models.} Form a joint table by taking the sign as an unbiased outcome for a chosen axis:
\begin{align*}
 p(s,o|i,j)&=p(o|i,s,j)/2,\\
 E_{ij}&=\sum_{s,o}so\,p(s,o|i,j)=vG_{ij}.
\end{align*}
Both outcome marginals are uniform. Equation~\eqref{eq:ontic} gives
\[
 p(s,o|i,j)=\int\mu_i(\mathrm d\lambda)\,\frac{(1+s a_i)(1+o b_j)}4.
\] When $I(J;\Lambda)=0$, $\mu_i=\mu$, so this is a Bell-local correlation representation. The Clauser--Horne--Shimony--Holt (CHSH) expression \cite{chsh} $E_{11}-E_{13}-E_{21}-E_{23}=5v/2$ cannot exceed 2 in such a representation; hence $v\leq4/5$. The attaining encoder proves sufficiency for this particular full table. The zero-axis-leakage threshold in the unrestricted response class therefore also follows from a known Bell inequality. For positive leakage the same rewriting identifies the optimization with a one-sided setting-dependence information cost for this specific three-by-three correlation table \cite{hallbranciard}. This is an algebraic correspondence, rather than an identification of experimental causal structures: the preparation sign here is an input to the encoder, whereas in a Bell experiment it is an outcome of a local measurement. No spacelike separation or Bell nonlocality experiment is assumed. The correspondence connects the exact information frontiers to setting-dependent correlation models.

\section{From relative-score learning to semantic reduction}\label{sec:application}
\subsection{Formation of the preparation contrast}
The preparation contrast can also be generated by a simple learning protocol. Fix the training axis $i$ and target sign $s$, and let $a\in\{\pm1\}$ denote the action sampled at each training step. Conditional on the current action and all previous trials, let the reward $R\in\{0,1\}$ obey $\Pr(R=1|a,i,s)=(1+as\delta)/2$, with $0\leq\delta\leq1$. Starting from $r_0=0$, a discounted pair-transfer update $r_{t+1}=(1-\gamma)r_t+\gamma a(2R-1)n_i$ preserves the zero-sum plane and the unit disk for $0<\gamma\leq1$. Here $t$ is the number of completed training trials, $\gamma$ is the learning rate, and $\delta$ is the difference between the reward probabilities of the favored and unfavored actions. Indeed,
\[
 \E[a(2R-1)|a,i,s]=a[2\Pr(R=1|a,i,s)-1]=s\delta.
\]
Writing $m_t=\E[r_t|i,s]$ and averaging the update over actions and rewards gives $m_{t+1}=(1-\gamma)m_t+\gamma s\delta n_i$. Iteration from $m_0=0$ gives the geometric sum $m_t=\gamma s\delta\sum_{k=0}^{t-1}(1-\gamma)^k n_i$. Thus the unconditional mean is
\begin{equation}\label{eq:training}
\mathbb E[r_t|i,s]=s\delta[1-(1-\gamma)^t]n_i.
\end{equation}
With sharp terminal readout, the six unconditional learned ensembles therefore reproduce Eq.~\eqref{eq:table} at $v_t=\delta[1-(1-\gamma)^t]$. For definiteness the action can be sampled from Eq.~\eqref{eq:readout} at the current state; the mean recurrence is independent of that sampling policy under the complementary reward law. The protocol prepares the required operational ensembles using a bounded pair-transfer rule. Equations~\eqref{eq:mnc} and \eqref{eq:free} then give the exact information costs at each trial; these are optimal simulation costs for the resulting terminal fragment, not the information retained by any particular training implementation. As an example, $\gamma=0.2$ and $\delta=0.95$ cross $v=2/3$ at step 6 and $v=4/5$ at step 9, without selection of successful runs.

\subsection{Preserving decisions while removing distinctions}
A labelled representation of the six preparations uses probability weights $w\in\Delta_5$, the five-dimensional probability simplex. Its comparison probabilities factor through the two-dimensional quotient $r=\sum_{i,s}w_{i,s}s v n_i$. If label-readout effects are initially available, their label distributions are operationally identifiable, the six vertices are affinely independent, and the simplex admits a noncontextual model. Restricting the readouts to the comparisons yields its operational shadow \cite{shadow}, which is not simplex-embeddable for $v>2/3$ by Sec.~\ref{sec:boundary}. A label-readout measurement that reveals the label with a fixed nonzero probability and otherwise returns an erasure retains affine independence; exact preparation equivalence arises only at zero reveal. This discontinuity concerns exact equivalence, not a physical phase transition.

The same distinction can be illustrated while keeping the terminal measurement set fixed. Appendix~\ref{app:physical} constructs a three-mode quantum channel $R_z$ ($0\leq z\leq1$) that contracts coherences with a common mode. For $2/3<v<1$, the six input preparations are affinely independent at every $z>0$; a vertex-label model therefore represents their fixed-time preparation--measurement fragment. At $z=0$, the six states lie in the two-dimensional trine plane and satisfy Eqs.~\eqref{eq:pair} and \eqref{eq:sign}. The comparison probabilities remain exactly those of Table~\ref{tab:probabilities} throughout, including $F>5/6$. With informationally complete terminal readouts, this is a physical retraction of the subsystem rather than merely a restriction of the measurements. The final fixed-time fragment is contextual. The changing tomographic statistics identify the lost distinctions, while the comparison table stays fixed. Information can remain in the bath. The change concerns the noncontextual representability of fixed-time preparation--measurement fragments. The information frontiers apply to classical simulations of the terminal trine table and its specified identities; they do not measure the entropy transferred to the bath or the information in a particular quantum dilation. The retraction illustrates how the operational identities underlying the obstruction can become exact in a physical subsystem.

\subsection{Classical determinism and decision performance}
The interval model recovered from Schr\"odinger's unpublished manuscript \cite{delsanto} motivates a deterministic sampler. For any operational probability $p$ use a uniform $u\in[0,1]$: output $+$ if $u<p$ and $-$ otherwise, and set $u'=u/p$ or $(u-p)/(1-p)$ respectively. Zero-probability branches are omitted. The conditional $u'$ is uniform, and using the prescribed operational state update after each outcome reproduces all finite outcome sequences by induction. For $v>0$ the specific hidden state $(r,u)$ preserves the axis in the opposite-pair mixtures, giving $I(J;\Lambda)=\log_2 3$. Its three deterministic response biases are each $+1$ or $-1$, so their sum cannot vanish: the fair-coin equivalence is relaxed. The uniform real seed is an ideal mathematical variable and this construction does not bound the storage or random-bit requirements of a finite-precision implementation. This example shows how deterministic simulation can reproduce the statistics by retaining preparation information and relaxing the measurement identity.

The reward-learning control in Appendix~\ref{app:reward} separates representational cost from reward performance. Adding a maximal-retention binary filter to a common score update and readout changes the effective retention of previous scores. A third, classical control that matches both this retention and the reward-update gain has exactly the same expected reward as the filter in any prescribed time-varying reward environment under uniform independent task sampling. The comparison identifies the source of the mean-performance difference without attributing it to the information cost. The frontiers quantify a distinct property: the information required to preserve operational equivalences.

\section{Discussion and conclusion}
The three-comparison model makes semantic minimality quantitatively testable. It distinguishes retaining information that is essential for prediction from retaining the identity of a procedure that is operationally redundant. With fair-coin equivalence enforced, classical simulations must retain preparation-axis information once matched-sign recall exceeds $5/6$. Relaxing the measurement equivalence raises the zero-axis-leakage ceiling to $9/10$. The exact frontiers and attaining encoders establish the trade-off across the entire visibility range. The reward-driven protocol shows how the thresholds can be reached through adaptation, without conditioning on successful learning runs. The physical retraction shows how a contextual fragment can emerge when operationally redundant distinctions are removed, even though its decision statistics remain unchanged. The matched-retention learning control isolates reward performance from this representational obstruction.

For an experimental test, the relevant operational identities must be established through independent calibration or justified secondary procedures \cite{mazurek}. Small residual distinguishability is not by itself a bound on hidden-state distinguishability. A physical implementation of the retraction could monitor the comparison table, informationally complete tomography of the subsystem and the common-mode population. These provide distinct tests of task preservation and state reduction. The quantitative results here are theoretical and simulated; their scope is the declared operational fragment and classical simulation architecture.

Semantic minimality therefore places a specific, calculable demand on probability representations. The obstruction identifies precisely which operational identities impose additional informational demands on a classical representation. By quantifying how relaxation of measurement equivalence changes the required preparation-axis information, the results provide a quantitative basis for studying shared-state decision architectures.

\paragraph{Data and code availability.} All results are theoretical or simulated. The accompanying Python scripts and CSV files provide the inputs, numerical verification, and simulation outputs, including checks of the physical retraction and the matched-retention control (see the ancillary files). No external dataset is used.

\section*{Acknowledgements}
This work was supported by the research grant SP018 from SOBIN Institute, LLC. ChatGPT (OpenAI) was used to assist with mathematical exploration, coding, and manuscript preparation.

\appendix
\section{Full-table lower-bound certificates}\label{app:lp}
For either response polytope, every allowed response vector has a convex decomposition $b(\lambda)=\sum_k w_k(\lambda)b^{(k)}$ into its vertices $b^{(k)}$. A measurable choice of weights is available, for example by a finite triangulation of the polytope. Sample the vertex index $K$ with probability $w_k(\lambda)$ conditionally on the original hidden state. This sampling does not depend on the preparation once $\lambda$ is specified. The refined encoder reproduces the original response probabilities because they are affine in $b$, and $I(J;\Lambda,K)=I(J;\Lambda)+I(J;K|\Lambda)=I(J;\Lambda)$. The decoder now uses only the vertex; discarding $\Lambda$ preserves every table entry and gives $I(J;K)\leq I(J;\Lambda)$ by data processing. Since vertex encoders are also allowed in the original problem, the two infima are equal. Thus the finite vertex search suffices for the optimal value: use the six vertices of $B$ in the measurement-noncontextual case or the eight cube vertices in the unrestricted case. No assumption of symmetric preparation distributions is needed.

Let $W_{i,s,b}\geq0$ be the six conditional preparation distributions over these vertices. The constraints are $\sum_b W_{i,s,b}=1$ and $\sum_b W_{i,s,b} b_j=svG_{ij}$ for each of the 18 signed preparation--measurement pairs. Set $p_{ib}=(W_{i,+,b}+W_{i,-,b})/6$ and $p_b=\sum_i p_{ib}$. For any strictly positive reference posterior $q^0_{i|b}$ with $\sum_i q^0_{i|b}=1$, Gibbs' inequality gives
\begin{align}
 I(J;b)&=\sum_{ib}p_{ib}\log_2\frac{3p_{ib}}{p_b}\\
 &\geq \sum_{ib}p_{ib}\log_2(3q^0_{i|b}).\label{eq:tangent}
\end{align}
The difference is $\sum_b p_b D_{\rm KL}(p_{J|b}\Vert q^0_{J|b})\geq0$ (zero-mass vertices are omitted). The right-hand side is linear in all preparation weights. Minimizing it over the full table is a linear program and provides a lower certificate for the original information cost. The explicit encoders in the theorems supply upper certificates. We choose the reference posteriors of these encoders, with a $10^{-10}$ probability floor followed by renormalization where needed at endpoints. Across 12 visibility values in each class, the numerical lower and upper certificates agree to $1.5\times10^{-10}$ bits or better. The reported numerical tolerance is not needed for the analytic proofs. The script \texttt{full\_table\_certificate.py} generates the certificate table. A second script, \texttt{audit\_independent.py}, first finds feasible supports and starting points by linear programming, then minimizes the full Shannon objective with a $10^{-12}$ probability regularization. It uses no analytic posterior or achieving encoder during optimization. Evaluating the unregularized information at the resulting feasible weights and a supporting lower bound from their computed posteriors brackets the optimum numerically. Across 28 conditions the maximum absolute width of this numerical bracket is $3.84\times10^{-6}$ bits and the largest equality-constraint residual is $1.61\times10^{-15}$. Floating-point LP bounds are numerical checks, not interval-arithmetic proofs. A separate LP maximizing $v$ confirms $2/3$ when all preparation equivalences are enforced, with or without the fair-coin constraint, and $4/5$ when only opposite-pair equivalence is required and responses are unrestricted.

\section{Fixed-comparison physical retraction}\label{app:physical}
Use three orthogonal modes to construct a quantum realization of the fixed-comparison retraction described in Sec.~\ref{sec:application}. Define the common mode and its complementary projection by
\[
|B\rangle=(1,1,1)^T/\sqrt3,\qquad Q=|B\rangle\langle B|,\qquad P=I-Q.
\]
Set $N_i=\sqrt3 P D_i P$, where $N_i$ is the signed comparison observable on the two-dimensional subspace orthogonal to the common mode, with
\[
D_1=\operatorname{diag}(1,-1,0),\quad D_2=\operatorname{diag}(0,1,-1),\quad D_3=\operatorname{diag}(-1,0,1).
\] They satisfy $N_i^2=P$ and $\sum_iN_i=0$. Their normalized overlaps are $\tr(N_iN_j)/2=G_{ij}$. The fixed comparison effects are $E_i=(I+N_i)/2$; a density operator $\rho$ has positive-outcome probability $\tr(\rho E_i)$. Since $N_i$ has eigenvalues $+1,-1,0$, these are valid effects, giving a fair response on the common mode. For a residual common-mode amplitude $z\in[0,1]$, take the completely positive trace-preserving quantum channel
\begin{equation}\label{reset}
 R_z(\rho)=P\rho P+z(P\rho Q+Q\rho P)+z^2 Q\rho Q+(1-z^2)\tr(Q\rho)P/2.
\end{equation}
Its Kraus operators are $P+zQ$ and $\sqrt{(1-z^2)/2}|d_\alpha\rangle\langle B|$ for $\alpha=1,2$ and an orthonormal basis $\{|d_1\rangle,|d_2\rangle\}$ of the range of $P$. Their adjoint products sum to $P+z^2Q+(1-z^2)Q=I$. Here $R_z^*$ is the adjoint channel defined by $\tr[R_z(\rho)E]=\tr[\rho R_z^*(E)]$. The identities $PN_i=N_iP=N_i$, $QN_i=N_iQ=0$ and $\tr(N_i)=0$ give
\begin{equation}
 \tr[R_z(\rho)N_i]=\tr(P\rho P N_i)=\tr(\rho N_i).
\end{equation}
Because $R_z$ also preserves trace, $R_z^*(E_i)=E_i$: every comparison probability is constant through the retraction. This example uses quantum dynamics explicitly. For $2/3<v<1$ let $|u_{i,s}\rangle$ be real unit eigenvectors of $N_i$ with eigenvalue $s$, and prepare $|\psi_{i,s}\rangle=\sqrt v|u_{i,s}\rangle+\sqrt{1-v}e^{\mathrm{i}\phi_{i,s}}|B\rangle$. Choose phase factors $(1,1,1,1,\mathrm{i},\mathrm{i})$ in the order AB+, AB-, BC+, BC-, CA+, CA- for $e^{\mathrm{i}\phi}$. Choose the sign of each eigenvector so that its largest absolute coordinate is positive. Explicitly, let $a=(1+1/\sqrt3)/2$, $b=(-1+1/\sqrt3)/2$, $c=-1/\sqrt3$. The AB eigenvectors are $(a,b,c)^T$ and $(b,a,c)^T$, and the BC and CA pairs are their cyclic permutations. To verify linear independence, suppose $\sum_{i,s}c_{i,s}|\psi_{i,s}\rangle\langle\psi_{i,s}|=0$ for real coefficients $c_{i,s}$. The imaginary part of its common-mode/dark block is proportional to $c_{3,+}|u_{3,+}\rangle+c_{3,-}|u_{3,-}\rangle$, since only the CA pair has imaginary phase. The two eigenvectors are orthogonal, so both coefficients vanish. The traceless part of the dark block is then proportional to $(c_{1,+}-c_{1,-})N_1+(c_{2,+}-c_{2,-})N_2$. The two comparison observables are linearly independent, giving $c_{i,+}=c_{i,-}$ for $i=1,2$. Finally the real common-mode/dark block is proportional to $c_{1,+}(|u_{1,+}\rangle+|u_{1,-}\rangle)+c_{2,+}(|u_{2,+}\rangle+|u_{2,-}\rangle)$. These two sums are independent because they are $(a+b,a+b,2c)^T$ and its cyclic permutation, with $a+b=1/\sqrt3$ and $2c=-2/\sqrt3$. All coefficients therefore vanish. This proves affine independence of the normalized preparations. Since $R_z$ is linearly invertible for $z>0$, the fixed-time preparation hull remains a simplex. With informationally complete terminal measurements a noncontextual model of this fixed-time preparation--measurement fragment uses the six vertex labels: each effect is represented by its six Born probabilities, and each mixture by its unique barycentric weights. At $z=0$ the common-mode population $1-v$ is redistributed uniformly over the dark subspace. Since the eigenprojector is $|u_{i,s}\rangle\langle u_{i,s}|=(P+sN_i)/2$, Eq.~\eqref{reset} gives
\[
 R_0(|\psi_{i,s}\rangle\langle\psi_{i,s}|)=v\frac{P+sN_i}{2}+(1-v)\frac{P}{2}=\frac{P+s v N_i}{2},
\]
 so all opposite-pair mixtures become physically identical on the subsystem. The fixed comparison score remains $F=(1+v)/2>5/6$. The resulting fixed-time fragment is contextual even when the terminal measurement set is unchanged.

With a common-mode energy $\Delta Q$ ($\Delta>0$), symmetric decay operators $L_\alpha=\sqrt{\kappa/2}|d_\alpha\rangle\langle B|$ generate (\ref{reset}) with $z=e^{-\kappa t/2}$ in the interaction picture, where $\kappa>0$ is the population decay rate. Exact finite-time reset can instead use a three-level bath with ground state $|0\rangle$ and two orthogonal excited states $|1\rangle,|2\rangle$ of energy $\Delta$. The energy-conserving coupling of strength $g>0$, $g(|f\rangle\langle B,0|+|B,0\rangle\langle f|)$ with $|f\rangle=(|d_1,1\rangle+|d_2,2\rangle)/\sqrt2$ and the bath initialized in $|0\rangle$ implements $R_{\cos(gt)}$ for $0\leq gt\leq\pi/2$ after tracing out the bath in the interaction picture (units $\hbar=1$). Free evolution adds a known common-mode phase, which does not affect the comparisons or the rank argument. The energy penalty, phase encoding and bath coupling specify the realization. The comparison effects have identical statistics throughout; the bath and other terminal effects need not lose all distinguishability. The endpoint comparison concerns fixed-time fragments. A theory containing the final preparations and their operational equivalences already contains the contextual fragment. Approximate residual coherence cannot be treated as exact operational equivalence without additional calibration. 

\section{Matched reward-learning control}\label{app:reward}
\begin{figure}[htbp]
 \centering\includegraphics[width=.84\linewidth]{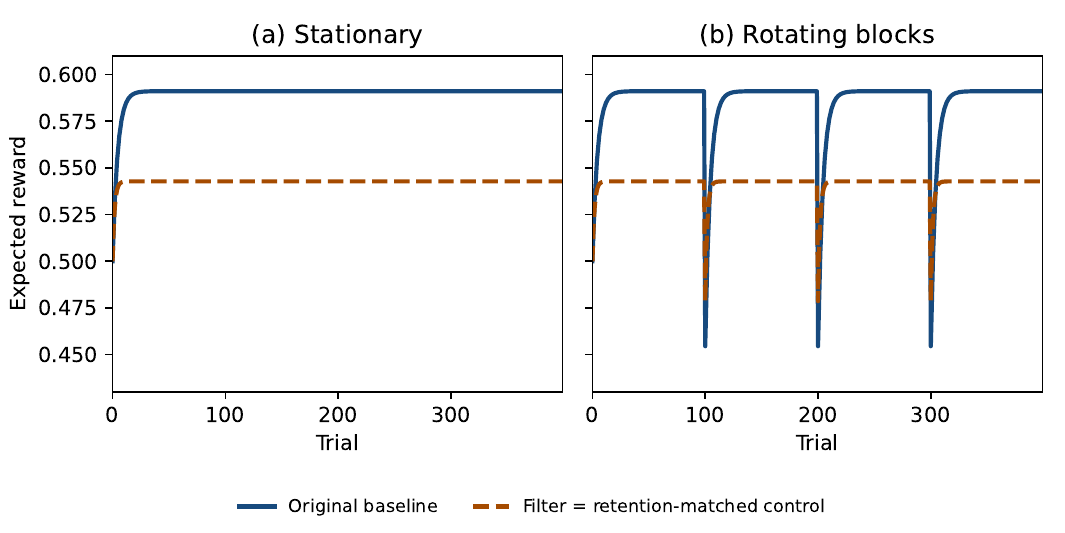}
 \caption{Analytic expected-reward trajectories (first 400 trials) at $\chi=0.9,\gamma=0.2$. Panels (a) and (b) show stationary and rotating-block rewards, respectively. Solid: original baseline; dashed: filter and retention- and gain-matched classical control (exactly coincident in mean). The reward magnitude is $\|g_t\|=0.9$ in both environments.}
 \label{fig:benchmark}
\end{figure}

To test the distinction between contextuality and reward, consider a TOW-inspired, discounted pairwise score baseline and a filter variant. Let $i$ be the task index and $s=\pm1$ the selected action. Both use a two-dimensional $r$ in the disk, the same affine readout $p(s|i,r)=(1+s\chi n_i\cdot r)/2$ with $0\leq\chi\leq1$, and the reward update $r\leftarrow (1-\gamma)r+\gamma s(2R-1)n_i$ for a Bernoulli reward $R$. In the filter variant, write $x=n_i\cdot r$ and $r_\perp=r-xn_i$. Immediately after the choice the state is updated by
\begin{equation}\label{filtermain}
 r\longmapsto\frac{(x+s\chi)n_i+\sqrt{1-\chi^2}\,r_\perp}{1+s\chi x},
\end{equation}
where only nonzero-probability branches are used; the baseline has no such update. Appendix~\ref{app:filter} derives this filter from explicit functional assumptions before identifying its quantum representation. This is a matched ablation of readout back-action, not a reproduction or performance ranking of the published TOW algorithm. Both are classical numerical simulations with matched task draws and common exogenous uniform random variates (the realized reward can differ when actions differ). Let $g_t$ be the environmental reward-preference vector at trial $t$, with $\|g_t\|\leq1$, and $\chi$ the readout strength (zero gives an unbiased choice; one gives the sharpest readout). With the three tasks sampled uniformly and complementary rewards $\Pr(R=1|i,s)=(1+s n_i\cdot g_t)/2$, the conditional mean of $s(2R-1)n_i$ given $i$ and the pre-choice state is $(n_i\cdot g_t)n_i$. Uniform task sampling and $\sum_i n_i n_i^T/3=I_2/2$ yield $g_t/2$. Define $\kappa=\sqrt{1-\chi^2}$. The nonselective (outcome-averaged) filter is obtained by multiplying each conditional output of Eq.~\eqref{filtermain} by $p(s|i,r)$. The normalization factors cancel, giving
\[
 \sum_{s=\pm1}p(s|i,r)r'_s=x n_i+\kappa r_\perp
 =\kappa r+(1-\kappa)(n_i\cdot r)n_i.
\]
The trine second-moment identity then gives the uniform-task mean $(1+\kappa)r/2$. The mean reward at fixed $i,r$ is $\sum_s p(s|i,r)\Pr(R=1|i,s)=1/2+\chi(n_i\cdot r)(n_i\cdot g_t)/2$. Averaging over the three tasks gives $1/2+\chi r\cdot g_t/4$. Let $m_t=\E r_t$. The exact ensemble recurrences are
\begin{align}
 m_{t+1}^{\mathrm{base}}&=(1-\gamma)m_t^{\mathrm{base}}+\gamma g_t/2,\\
 m_{t+1}^{\mathrm{filter}}&=(1-\gamma)(1+\kappa)m_t^{\mathrm{filter}}/2+\gamma g_t/2,\\
 \E R_t&=1/2+\chi m_t\cdot g_t/4.
\end{align}
For stationary nonzero $g$, $0<\gamma<1$ and $0<\chi\leq1$, the filter yields strictly less long-run expected reward than the baseline:
\begin{equation}
 \bar R_{\mathrm{base}}=\frac12+\frac{\chi\|g\|^2}{8},\quad
 \bar R_{\mathrm{filter}}=\frac12+\frac{\chi\|g\|^2}{8}\frac{\gamma}{1-(1-\gamma)(1+\kappa)/2}.
\end{equation}
\paragraph{Retention- and gain-matched control.} Readout back-action attenuates the cross-axis preference before the common reward update. To isolate that mechanism, define the effective retention coefficient
\[
 \alpha=(1-\gamma)(1+\kappa)/2
\]
and consider a classical update with no outcome-conditioned filter:
\begin{equation}\label{eq:matched-control}
 r_{t+1}^{\mathrm{match}}=\alpha r_t^{\mathrm{match}}+\gamma s(2R-1)n_i.
\end{equation}
The same readout and reward law are used. The reward gain remains $\gamma$, while the retention is matched to the filter. Since $0\leq\alpha\leq1-\gamma$, the triangle inequality gives $\|r_{t+1}^{\mathrm{match}}\|\leq\alpha+\gamma\leq1$ for every trial, so this is a valid update on the original disk. Its conditional mean reward increment is again $\gamma g_t/2$, and hence
\begin{equation}\label{eq:matched-mean}
 m_{t+1}^{\mathrm{match}}=\alpha m_t^{\mathrm{match}}+\gamma g_t/2.
\end{equation}
This is the filter's mean recurrence exactly. For equal initial means, induction gives $m_t^{\mathrm{match}}=m_t^{\mathrm{filter}}$ at every trial, so the two expected rewards are also equal for any prescribed sequence $g_t$ under the stated independent, uniform task sampling. The equality concerns ensemble means, not individual trajectories or outcome correlations. The mean-performance difference between the original baseline and filter is thus fully accounted for by effective retention in this model. For nonstationary $g_t$, faster forgetting can instead be beneficial. For example, take $g_t=g_0(\cos(\omega t),\sin(\omega t))^T$, where $g_0$ is the reward magnitude and $\omega$ is the angular change per trial. For a retention coefficient $\eta<1$, the mean-state recurrence yields, after the initial transient, $m_t=\frac{\gamma}{2}\sum_{k=0}^\infty \eta^k g_{t-1-k}$. Taking the dot product with $g_t$ and summing the geometric series gives
\[
 \overline R(\eta)=\frac12+\frac{\chi\gamma g_0^2}{8}\frac{\cos\omega-\eta}{1-2\eta\cos\omega+\eta^2}.
\]
At $\chi=0.9$, $\gamma=0.2$, $g_0=0.9$ and $\omega=\pi/4$, this gives $0.496671$ for the original baseline ($\eta=1-\gamma$) and $0.504674$ for both the filter and the retention-matched control ($\eta=\alpha$). Thus the sign of the performance difference can reverse with the temporal environment. In the tested 100-trial rotating-block environment the baseline also wins at all nine tested strength/learning-rate settings. A simulation of 2048 replicates of 1200 trials for each of 18 conditions corroborates the exact ensemble formula using the conditional reward probability of each realized action as the Monte Carlo observable (maximal discrepancy of condition means $5.85\times10^{-4}$). For stationary runs we average trials 201--1200; for the rotating environment we average all 1200 trials. At $\chi=0.9,\gamma=0.2$, the corresponding analytic mean rewards are $0.591125$ versus $0.542817$; rotating-block horizon means are $0.584480$ versus $0.541350$. All three controls were also simulated using an independent random seed under the same task and reward conditions (2048 replicates, 1200 trials, 18 conditions). The maximum difference between its simulated mean reward and its exact prediction was $4.88\times10^{-4}$. Figure~\ref{fig:benchmark} shows the first 400 trials of the analytic trajectories; the retention-matched and filter curves coincide. These are reward probabilities, not matched-sign recall $F$. 

\section{Derivation of the binary filter}\label{app:filter}
The matched control uses the unit disk and the attenuated version of the readout in Eq.~\eqref{eq:readout}, with strength $\chi$. We derive the maximal-retention update within that state space. The additional functional assumptions specify this filter; they are not used in the information-cost theorems. Related work on sequential readout and its order invariants is given in Ref.~\cite{qq}.

For an unnormalized state $(u,x,y)$, where $u$ is its probability weight and $x,y$ are the longitudinal and transverse score components multiplied by $u$, positivity means $u\geq\sqrt{x^2+y^2}$. The normalized vector for $u>0$ is $(x/u,y/u)$. In these coordinates, a binary weak readout with strength $\chi$ has outcome mass $u'=(u+s\chi x)/2$. For $0\leq\chi\leq1$ and $s=\pm1$, assume a positive linear outcome map and normalized stability at the two sharp poles whenever their outcome probability is nonzero. A pole with zero outcome probability has zero unnormalized output by positivity. The two input pole vectors $(1,1,0)$ and $(1,-1,0)$ must map to $(1+s\chi)(1,1,0)/2$ and $(1-s\chi)(1,-1,0)/2$, respectively. Their half-sum and half-difference fix the columns of the linear map corresponding to $u$ and $x$. The remaining column, for the transverse component, gives $x'=(x+s\chi u)/2+c y$, $y'=k y/2$. For a boundary state $u=1$, $x=\pm\sqrt{1-\epsilon^2}$ and $y=\epsilon$ with $\epsilon$ of either sign, the linear term in $u'^2-x'^2-y'^2$ is $-c(x+s\chi)\epsilon$ at the corresponding pole. Choose a pole with $x+s\chi\ne0$; positivity for both signs of $\epsilon$ forces $c=0$. Then
\begin{equation}
4(u'^2-x'^2-y'^2)=(1-\chi^2)(u^2-x^2-y^2)+(1-\chi^2-k^2)y^2.
\end{equation}
On a boundary state with $y\ne0$, positivity therefore requires $k^2\leq1-\chi^2$, which is also sufficient on the entire cone. The nonselective transverse component is multiplied by the average of the two outcome-specific coefficients $k_+$ and $k_-$. Maximizing this retention without sign reversal requires each coefficient to attain its positive upper bound, $k=\sqrt{1-\chi^2}$. The normalized update becomes
\begin{equation}\label{filter}
 (x,y)\mapsto\left(\frac{x+s\chi}{1+s\chi x},\frac{\sqrt{1-\chi^2}y}{1+s\chi x}\right).
\end{equation}
For normalized states identify $\rho=(I+xZ+yX)/2$, where $X=\left(\begin{smallmatrix}0&1\\1&0\end{smallmatrix}\right)$ and $Z=\operatorname{diag}(1,-1)$ are Pauli matrices. It is a real density matrix precisely when the original state is in the disk; the readout and update are the Born rule and L\"uders square-root instrument with $E_s=(I+s\chi Z)/2$ and $\rho_s=\sqrt{E_s}\rho\sqrt{E_s}/\operatorname{Tr}(E_s\rho)$ for nonzero outcome probability. The real formula follows without quantum amplitudes; pole stability and maximal retention select it among positive filters.

\end{document}